\documentclass[letterpaper]{article} 
\usepackage[preprint]{aaai2027}  
\usepackage[hyphens]{url}  
\usepackage{graphicx} 
\usepackage{natbib}  
\usepackage{caption} 
\usepackage{amsmath,amssymb,amsthm,mathtools}
\usepackage{bm}
\usepackage{booktabs}
\usepackage{multirow}
\usepackage{array}
\usepackage{makecell}
\usepackage{xspace}
\usepackage{algorithm}
\usepackage{enumitem}

\newtheorem{proposition}{Proposition}

\theoremstyle{definition}

\theoremstyle{remark}
\newtheorem{remark}{Remark}

\newcommand{\R}{\mathbb{R}}
\newcommand{\E}{\mathbb{E}}
\newcommand{\J}{J}
\newcommand{\Jbar}{\bar{J}}
\newcommand{\dmodel}{d}

\newcommand{\numseeds}{C}

\newcommand{\fro}[1]{\lVert #1 \rVert_{F}}

\newcommand{\ulp}{\mathrm{ulp}}
\newcommand{\gdn}{\textnormal{\textsc{gdn}}\xspace}
\newcommand{\lensname}{Jacobian lens\xspace}
\newcommand{\sys}{\textnormal{\textsc{CotCache}}\xspace}
\newcommand{\vone}{\textnormal{\textsc{cc-v1}}\xspace}
\newcommand{\vtwo}{\textnormal{\textsc{cc-v2}}\xspace}
\newcommand{\fullfast}{\textnormal{\textsc{tuned-replay}}\xspace}
\newcommand{\exactreplay}{\textnormal{\textsc{exact-replay}}\xspace}
\newcommand{\tabemph}[1]{\textbf{#1}}
\newcommand{\yes}{\textsc{yes}}
\newcommand{\no}{\textsc{no}}

\DeclareRobustCommand{\cotcacherepo}{%
  \mbox{%
    \pdfstartlink attr{/Border [0 0 0]} user{%
      /Subtype /Link /A << /S /URI /URI (https://github.com/songhe1998/cotcache) >>}%
    \texttt{github.com/songhe1998/cotcache}%
    \pdfendlink}%
}

\graphicspath{{figures/}}
\title{Cotangent Caching: Fast and Certified Many-Cotangent
Differentiation for Recurrent Language Models%
\thanks{Accepted at the Forty-First AAAI Conference on Artificial Intelligence
(AAAI-27). Extended version with technical appendices.
Code: \cotcacherepo.}}
\author{Songhe Wang, David J. Miller}
\affiliations{Pennsylvania State University\\
sxw5765@psu.edu, djm25@psu.edu}

\begin{document}
\raggedbottom

\maketitle

\begin{abstract}
Many model-analysis workloads require evaluating thousands of
vector--Jacobian products (VJPs) on a single forward execution. Standard
reverse-mode automatic differentiation scales poorly in this regime; for
instance, fitting the \lensname{} on a 27B recurrent language model takes 336
seconds per prompt due to the redundant reconstruction of recurrent backward
states. To resolve this bottleneck, we propose \sys, an execution engine that
explicitly materializes and reuses the fixed-primal pullbacks of
low-rank-update recurrent layers. By compiling each recurrent core into a
structured operator applied via batched GEMMs, \sys employs a graph-free,
layer-major sweep to propagate 512 cotangents simultaneously, keeping only one
block boundary live. Empirically, \sys completes a 5,120-cotangent extraction
in 83.6 seconds per prompt on an H200 GPU, achieving a 4.0$\times$ speedup
over the reference implementation and outperforming the strongest
estimator-preserving replay by 1.25$\times$. Our cost model confirms that
these gains scale favorably with recurrent state size and memory pressure,
and identifies the regime where caching does not pay. Finally, through a
multi-tiered validation protocol---spanning bitwise equality to downstream
readout integrity---we demonstrate that \sys preserves the published
estimator, in stark contrast to heavily fused training kernels that
inadvertently distort layer-wise rankings.
\end{abstract}

\section{Introduction}

An emerging paradigm in model-analysis workloads relies on reusing a single
forward execution while querying a massive number of its derivatives. Notable
applications of this pattern include relation decoding, Jacobian-regularized
representation learning, finite-width Neural Tangent Kernel (NTK) analysis,
and influence-function audits
\citep{hernandez,jacsae,ntkfast,grosse2023influence}. Unlike standard
training frameworks---where the primal and derivative computations are
strictly balanced---these analytical tasks hold the primal computation fixed
but demand thousands of vector--Jacobian products (VJPs).

\begin{figure*}[t]
\centering
\includegraphics[width=\textwidth]{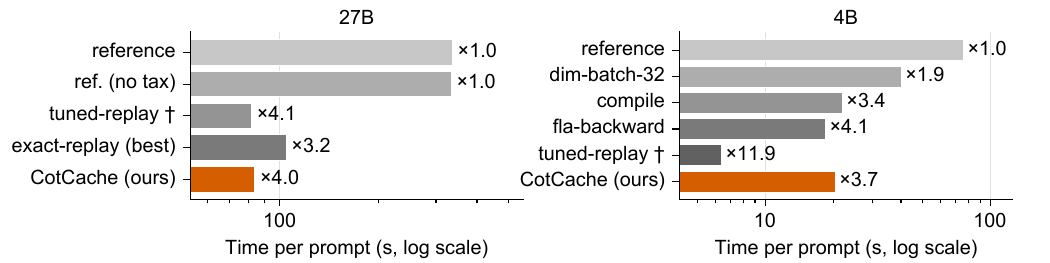}
\caption{Wall-clock per prompt for the 5,120-cotangent extraction. At 27B,
\sys is $4.0\times$ faster than the released implementation and
$1.25\times$ faster than the strongest estimator-preserving replay. The
fused \fullfast path reaches similar runtime but does not pass the
estimator-preservation checks on this model. At 4B the fused path is faster.}
\label{fig:ladder}
\end{figure*}

A particularly demanding instance of this workload is the \lensname{}
\citep{workspace2026,jacobianlensrepo}. For every residual-stream boundary,
it necessitates estimating the population Jacobian with respect to the final
residual state, subsequently utilizing this matrix for critical operations
such as reading, patching, and ablation. In practice, on the 27B-parameter
Qwen3.6 architecture, the standard reference implementation consumes
336.1~s per prompt, translating to an exorbitant 93 GPU-hours for 1,000
prompts. Moreover, it achieves a mere 16.7\% of the H200 GPU's measured
matrix-multiplication throughput (Figure~\ref{fig:ladder}). Because this rigorous fitting process must
be repeated across different models, checkpoints, and audited corpora, the
sheer computational overhead fundamentally limits its routine application.

This performance bottleneck is inherently structural. Standard reverse-mode
automatic differentiation (AD) is engineered to consume a backward graph
exactly once. Consequently, the reference implementation, which propagates
eight output directions per pass, is forced to redundantly reconstruct
identical recurrent backward states for every new batch of cotangents.
Scaling the cotangent batch size offers rapidly diminishing returns, as the
retained computational graph and compiler workspace quickly exhaust the
141-GiB device memory ceiling. Alternative strategies prove equally
unavailing: forward-mode AD is heavily disadvantaged because a single VJP
evaluates all requested layers simultaneously, whereas a Jacobian--vector
product (JVP) isolates only one. Furthermore, while stochastic probes can
provide unbiased estimates, their measured deviation spectra lack the
low-rank structure necessary to form a competitive approximation
(Section~\ref{sec:workload}).

To circumvent these fundamental limitations, our central insight is that such
workloads must reuse the \emph{fixed-primal pullback} itself, rather than
merely caching forward activations. This principle parallels the utility of
the KV cache in autoregressive decoding: when a fixed computational object is
subjected to numerous queries, materializing a specialized, query-optimized
representation yields substantial dividends \citep{vllm}. Specifically, for
low-rank-update recurrent layers---such as those intrinsic to gated DeltaNet,
DeltaNet, GLA, and RWKV-7---the fixed-primal pullback exhibits a
semiseparable structure. Building on this, we introduce \sys, an execution
engine that compiles this structure once per prompt and applies it to massive
cotangent batches via dense GEMM operations.

Two subsequent design choices elevate this localized operator into an
end-to-end system. First, we engineer a layer-major sweep engine that
propagates a resident slab of 512 cotangents through analytic pullbacks for
every model component, ensuring that no autograd graph occupies the critical
hot path. Second, we establish a tiered correctness contract that rigorously
distinguishes mathematical equivalence from low-precision implementation
fidelity. This distinction is vital in practice: on the 27B model, while a
fused training backward pass \citep{flashattention,flalib} achieves a similar
runtime, it introduces a
$10^{-3}$-class per-core discrepancy. This numerical drift is amplified along
the reverse chain, ultimately scrambling shallow- and mid-layer rankings.
Consequently, we report such fused methods separately from
estimator-preserving implementations rather than treating runtime alone as
sufficient.

Empirically, on a single H200 GPU, \sys completes a 5,120-cotangent
extraction in 83.6~s per prompt. This represents a 4.02$\times$ acceleration
over the released baseline and a 1.25$\times$ improvement over the strongest
estimator-preserving replay strategy. Across an extended benchmark of 50
frozen prompts, \sys sustains an average of 79.32~s per prompt, a
1.40$\times$ speedup over that preserving replay. However, this gain is
regime-dependent: at the 4B parameter scale, the fixed overheads of caching
outweigh the cost of rebuilding a recurrent core that is cheap to rebuild. To
contextualize these findings, our validated cost model demonstrates that
caching performance scales favorably with recurrent state size, the
proportional weight of recurrent layers, the sheer volume of requested
cotangents, and the memory-limited cotangent width of the best admissible
replay method.

In summary, this paper makes three core contributions:
\begin{itemize}
  \item We derive a reusable, structured fixed-primal pullback for
  low-rank-update recurrent layers, proving that its application constitutes
  an exact mathematical identity in real arithmetic.
  \item We design a graph-free, layer-major execution engine capable of
  reusing this pullback across thousands of VJPs, all while strictly bounding
  the live memory working set to a single block boundary and one cotangent
  slab.
  \item We introduce an estimator-preserving correctness protocol.
  Leveraging this protocol alongside end-to-end measurements and a
  theoretical cost model, we map the operational regime where backward-map
  caching is most advantageous.
\end{itemize}

\section{Workload, Baselines, and Design Targets}
\label{sec:workload}

\subsection{The Jacobian-lens estimator}

Let $h_\ell(x)\in\R^{T\times d}$ denote the residual-stream states at
boundary $\ell$ for prompt $x$, and let $h_L$ represent the final
pre-unembedding state. For the set of valid positions $V$, the per-prompt
matrix is formulated as the mean of the position-specific Jacobians,
\begin{equation}
J^{(x)}_\ell
= \frac{1}{|V|}
  \sum_{p\in V}\sum_{p'\in V}
  \frac{\partial h_L[p']}{\partial h_\ell[p]},
\label{eq:lens}
\end{equation}
and the fitted lens is defined as the expectation over prompts,
$\Jbar_\ell=\E_x[J^{(x)}_\ell]\in\R^{d\times d}$. The downstream readout then
applies the model's inherent normalization and unembedding transformations to
this matrix.

The reference implementation operationalizes this by injecting one-hot output
directions at all valid target positions, aggregating their cotangents, and
subsequently averaging the input gradients over valid source positions.
Crucially, due to decoder causality, all terms where the source position
strictly follows the target position vanish. Thus, this
position-summed seed acts as an exact evaluation of
Equation~\ref{eq:lens}, rather than a mere positional approximation. We
rigorously verified this identity on the production path, confirming a
relative error of only $4.2\times10^{-7}$. For a 27B model extracting the
full lens, $C=d=5{,}120$ output directions are required. Because a single
backward pass inherently services every requested layer, there remains no
further opportunity for layer-level batching.

\subsection{Replay cost and baseline semantics}

We classify an implementation as a \emph{replay} if it executes the
activation backward pass exactly once per cotangent batch. Extracting $C=d$
rows under this paradigm necessitates $\lceil d/B\rceil$ discrete backward
passes. For the architectural family analyzed herein, the per-prompt
computational cost can be analytically approximated as
\begin{equation}
F_{\mathrm{replay}}
\approx
2TL(4d^2+3d d_{\mathrm{ff}})B
\left(\left\lceil\frac{d}{B}\right\rceil+1\right),
\label{eq:replay-flops}
\end{equation}
evaluating to 2.04~PFLOP for Qwen3.5-4B and 31.3~PFLOP for Qwen3.6-27B; the
instrumented tuned replay executes 31.47~PFLOP. When benchmarked against the
H200 GPU's measured peak bf16 throughput of 556~TFLOP/s, the theoretical
arithmetic floor for the 27B replay stands at 56.6~s per prompt; remarkably,
the released reference implementation requires 336.1~s.

Meaningful runtime comparisons require strict adherence to estimator
semantics. An implementation is deemed \emph{estimator preserving} only if it
matches the core arithmetic of the reference under the correctness contract
of Section~\ref{sec:correctness}. Table~\ref{tab:baseline-taxonomy} separates
that property from throughput. While a fused training backward pass provides
a useful engineering upper bound, it fails to preserve the published
estimator on the 27B model. Conversely, the strongest genuinely preserving
replay, which we call \exactreplay{}, is compiled taped AD at $B=8$: wider
batches trigger out-of-memory errors once compilation workspace is included.

\begin{table*}[t]
\centering
\small
\setlength{\tabcolsep}{3.0pt}
\begin{tabular}{@{}l l c c r r@{}}
\toprule
Implementation & Recurrent backward & Estimator? & Width & 1 prompt & 50 prompts \\
\midrule
Released reference & taped AD & \yes & $B=8$ & 336.1~s & -- \\
\exactreplay{} (best) & taped AD + compilation & \yes & $B=8$ (memory limit) & 104.4~s & 111.5~s \\
\fullfast{} & fused training backward + compilation & \no{} at 27B & $B=24$ & 81.9~s & 80.24~s \\
\sys{} & cached pullback + graph-free sweep & \yes & slab $=512$ & 83.6~s & 79.32~s \\
\bottomrule
\end{tabular}
\caption{Baseline taxonomy for the 5,120-cotangent 27B extraction. The fused
training path is reported for systems context, but it is not included in the
estimator-preserving class on this model. Corpus numbers use the same 50
frozen prompts for every implementation.}
\label{tab:baseline-taxonomy}
\end{table*}

By explicitly avoiding repeated reconstruction of the recurrent state, our
cached schedule executes only 27.55~PFLOP, establishing a lower arithmetic
floor of 49.5~s. This delta in PFLOPs is modest relative to the MLP-dominated
total, but it represents a fundamental class difference: replay mechanisms
incur the recurrent transition cost per cotangent batch, whereas \sys incurs
it merely once per prompt.

\subsection{Low-rank-update recurrent layers}

The structural composition of these models is characterized by interleaved
attention and recurrent blocks: Qwen3.6-27B utilizes 47 gated-DeltaNet
(\gdn{}) token mixers alongside 16 attention blocks, whereas Qwen3.5-4B
employs 24 \gdn{} and 8 attention blocks \citep{qwen3}. Suppressing
layout-dependent transposes, one recurrent head has matrix state $S_t$ and
update
\begin{equation}
\begin{aligned}
S_t &= \mathcal{A}_t(S_{t-1}) + \beta_t k_t v_t^{\top}, \\
A_t &= \alpha_t(I-\beta_t k_tk_t^{\top}),
\qquad o_t=S_t^{\top}q_t,
\end{aligned}
\label{eq:gdn-forward}
\end{equation}
where $\alpha_t=e^{g_t}$, $\beta_t$ is the write strength, and $k_t$ is
$\ell_2$ normalized. Within a single recurrent head, the state transition
fundamentally behaves as a scaled identity augmented by a rank-one
correction. This specific low-rank-update family broadly encompasses DeltaNet
(where the scaling factor is unity), GLA (featuring a diagonal transition),
and RWKV-7 (which combines a diagonal transition with a rank-one update)
\citep{katharopoulos2020transformers,schlag2021linear,deltanet,gla,gdn,rwkv7}.
We have verified these structural transition forms directly against the
underlying installed kernel call sites.

\subsection{Why optimize the exact computation?}

Let $M_\ell\in\R^{Pd\times Pd}$ be the token-level Jacobian for one prompt,
restricted to the $P=|V|$ valid source and target positions. The
Jacobian estimator is the two-sided contraction
\begin{equation}
J_\ell
= \frac{1}{P}
(\bm{1}_P^{\top}\otimes I_d)
M_\ell
(\bm{1}_P\otimes I_d),
\label{eq:two-sided}
\end{equation}
as derived in Appendix~\ref{app:proofs}. Two negative results follow.
First, subsampling target
positions alters the estimator's intrinsic nature without meaningfully
alleviating the dominant cost of the backward pass. Second, the forward-mode
AD dual proves computationally disadvantageous: while a VJP yields gradients
for all layer boundaries simultaneously, a JVP isolates only a single
boundary, introducing a penalty proportional to $2L$ under a single-direction
oracle model.

Although stochastic random probes can generate unbiased sketches, they fail
to improve upon the fixed computational budget in the practical regimes we
evaluated. Under a fixed budget $\mathcal{B}=Nk$ of $N$ prompts and $k$ fresh
Haar probes per prompt, the sketch mean squared error decreases monotonically
as $k$ increases whenever $\Jbar_\ell\ne 0$ and is constant otherwise;
exact enumeration minimizes it in either case. With a running-mean
control variate it approaches $d\Delta^2/\mathcal{B}$ and is asymptotically
independent of the split. Furthermore, low-rank deflation techniques only
offer benefits if the per-prompt deviations predominantly concentrate within
a highly restricted subspace. Empirical spectral analysis on a 4B model
reveals that capturing 90\% of the deviation energy requires over 1,024 of
2,560 directions, and the best charged configuration reaches only
1.97$\times$ (Table~\ref{tab:rho-supp}), limiting the benefit of such
approximations. Appendix~\ref{app:proofs} derives the fixed-budget result.

\section{System Overview}
\label{sec:overview}

\sys fundamentally shifts the unit of computational reuse: from the entire
backward pass to the fixed-primal pullback. Traditional replay mechanisms
either retain or repetitively reconstruct an AD graph, ushering a
memory-constrained cotangent batch through it until all requisite rows are
resolved. In contrast, \sys orchestrates three distinct phases per prompt:

\begin{enumerate}
  \item \textbf{Capture.} The system executes the official model forward pass
  once under a \texttt{no\_grad} context, persistently storing block-boundary
  activations alongside essential local statistics.
  \item \textbf{Compile.} The engine synthesizes the structured recurrent
  factors of Section~\ref{sec:pullback} while simultaneously constructing
  minimal primal caches designed to support closed-form shell VJPs.
  \item \textbf{Sweep.} Operating entirely graph-free, the system propagates
  ten independent slabs, each containing 512 cotangents, in strictly reverse
  layer order. Each block consumes the slab at its output boundary and
  overwrites it with the computed input cotangent. No autograd invocation
  occurs within this hot path.
\end{enumerate}

This tripartite design resolves three tightly coupled systems challenges.
First, the recurrent core leverages a representation whose compilation cost
remains completely agnostic to the volume of queries. Second, the surrounding
architectural layers employ a schedule that entirely circumvents the need for
a computational graph whose footprint grows with depth and cotangent width.
Finally, to guarantee that reassociated low-precision operators maintain
mathematical integrity, we deploy a validation target that far exceeds the
stringency of a simple end-to-end tolerance check. Sections~\ref{sec:pullback},
\ref{sec:engine}, and \ref{sec:correctness} address these challenges in turn.

The complete 27B operator cache occupies 75.6~GiB, including 26.6~GiB of
recurrent factors. By maintaining only a single block boundary and one
cotangent slab live at any given moment, \sys constrains its transient
working set by the network depth, rather than the computationally prohibitive
product of depth and requested rows.

\section{Structured Fixed-Primal Pullbacks}
\label{sec:pullback}

By isolating a single recurrent core and fixing its primal trajectory, the
linear backward recurrence governing the state adjoint,
\begin{equation}
\bar S_{t-1}
= \mathcal{A}_t^{*}(\bar S_t) + R_t,
\qquad
R_t=q_t\bar o_t^{\top},
\label{eq:adjoint-recurrence}
\end{equation}
can be resolved into a discrete Green's representation. Here
$\bar S_t=\partial\mathcal{L}/\partial S_t$ and
$\bar o_t=\partial\mathcal{L}/\partial o_t$ for a scalar contraction
$\mathcal{L}$ of the outputs, and $\mathcal{A}_t^{*}$ is the adjoint of the
fixed linear transition in Equation~\ref{eq:gdn-forward}. In this
formulation, every state adjoint emerges as the precise summation of future
source terms, systematically transported backwards through the product of
fixed transitions. Crucially, the only elements dependent upon the injected
seed are these source terms $R_t$; all transition products are exclusively
dictated by the primal execution.

For the broader family of low-rank-update architectures, these transition
products naturally manifest a semiseparable structure---serving as the
fixed-primal, reverse-mode analogue to the chunked WY formulations prevalent
in forward training kernels \citep{gdn,mamba2}. By systematically isolating
\begin{equation}
w_{t,j}=(A_{t+1}\cdots A_j)q_j,
\qquad j\ge t,
\label{eq:w-factor}
\end{equation}
the response at time $t$ to a unit output cotangent injected at a future time
$j$, \sys strategically materializes and stores the causally triangular
factors
\begin{equation}
\begin{aligned}
W[t,j] &= w_{t,j}, \\
Z[t,j] &= k_t^{\top}w_{t,j}, \\
U[t,j] &= S_{t-1}^{\top}
         (I-\beta_t k_tk_t^{\top})w_{t,j}.
\end{aligned}
\label{eq:cache-factors}
\end{equation}
These factors are meticulously constructed via the descending recursion
$w_{t,j}=A_{t+1}w_{t+1,j}$. For $H$ heads and sequence length $T$, the build
cost is $O(HT^2d_k)$ and the storage is $HT^2(d_k+d_v+1)$ values per layer.

Consequently, substituting Equation~\ref{eq:cache-factors} into the
sequential reverse recurrence transforms each core-input cotangent
calculation into a dense contraction; for example,
\begin{equation}
\bar\delta_t
= \sum_{j\ge t} Z[t,j]\bar o_j,
\qquad
\bar g_t
= \alpha_t\sum_{j\ge t}
  \langle \bar o_j,U[t,j]\rangle,
\label{eq:dense-contractions}
\end{equation}
with analogous contractions for the remaining inputs. When these contractions
are batched across numerous cotangents, they natively map to dense GEMM
operations, thereby completely purging the application path of both
sequential state recurrence and autograd graph overhead.

\begin{proposition}[Exactness of the cache]
For any arbitrary batch of output cotangents, these dense contractions yield
the exact same five core-input cotangents as the traditional sequential
reverse recurrence, holding as a strict identity in real arithmetic.
Moreover, under the model's gate constraints $0<\alpha_t\leq1$ and
$0\leq\beta_t\leq1$, the \gdn{} transition satisfies
$\lVert A_t\rVert_2\leq1$, so the factor compilation process is strictly
non-expansive, completely obviating the need for compensated accumulation
mechanisms.
\end{proposition}

The proof follows by expanding Equation~\ref{eq:adjoint-recurrence}, grouping
terms by injection time, and substituting the low-rank transition.
Appendix~\ref{app:algorithm} gives the pseudocode, proof, and storage costs.
Because computational causality ensures that restricting operations to valid
positions remains an identity, this per-seed correctness naturally scales to
encompass any size of cotangent batch. To maintain a lean memory footprint,
rather than caching the entire trajectory for the $q$-gradient computation,
\sys dynamically reconstructs it in brief chunks during the application
phase.

On the 27B model architecture, one recurrent cache takes 17.3~ms to build,
and the factors for all 47 layers take 0.8~s and 26.6~GiB. Applying the
complete recurrent-core pullbacks across all 5,120 cotangents requires a mere
15.7~s; the build phase accounts for just 0.5\% of this stage, achieving
break-even at roughly 200 cotangents---a threshold that the \lensname{}
surpasses by an order of magnitude.

\section{Graph-Free Full-Network Execution}
\label{sec:engine}

Materializing the recurrent core in isolation is insufficient; the
fixed-primal pullback must also traverse projections, short causal
convolutions, normalization layers, attention mechanisms, and MLP blocks.
Retaining a 63-block computational graph while threading thousands of
cotangents through it is memory-prohibitive, yet continuously rebuilding
localized graphs for every seed tile incurs unacceptable redundancy. Our
first implementation, \vone, used the structured core but replayed taped
shell operations for each tile of 64 cotangents; it required 80 local replays
and took 158.5~s per prompt.

To resolve this, the \vtwo engine used by \sys orchestrates a strictly
layer-major operation. Following a 1.7~s Capture and a 1.7~s Compile phase,
the 80.2~s Sweep propagates a monolithic fp32 cotangent slab of shape
$[512,111,d]$ purely in place, cascading from boundary $L-1$ down to
boundary~1; ten independent slabs cover all output directions, and the stages
sum to the 83.6~s single-prompt result. Every shell pullback is meticulously
authored against the previously cached primal values. For instance,
SiLU-gated MLPs directly leverage the backend's native
\texttt{silu\_backward} primitive at unit cotangent to preserve exact dtype
semantics; the short causal convolution uses a transposed convolution;
query/key normalization and gated RMSNorm use closed-form VJPs at cached
statistics; and attention blocks are processed via a bespoke analytic
fixed-primal backward. Each component is validated independently before
composition (Section~\ref{sec:correctness}).

This layer-major scheduling confers two paramount memory advantages. First,
the localized cache for any given block is deeply amortized across the
expansive 512-wide cotangent slab. Second, the system strictly ensures that
the cotangent at only a single boundary remains live at any moment,
permanently preventing the memory footprint from scaling conjunctively with
depth and row volume. The 512-wide slab is large enough to expose GEMM
efficiency: widths 64, 128, and 256 change the total runtime by less than
0.5\%, indicating that the final design is not limited by small-matrix launch
efficiency. Because the seed slabs are structurally independent, this
execution paradigm is exactly row-parallel, paving the way for multi-device
scaling without requiring any communication-heavy reductions.

\section{An Estimator-Preserving Correctness Contract}
\label{sec:correctness}

A mathematical identity in real arithmetic provides an insufficient
validation target for a deep, mixed-precision bf16 pipeline. Low-precision
reassociation inherently shifts rounding locations, meaning a simplistic
end-to-end tolerance threshold might reject two benign implementations while
erroneously validating a locally biased kernel whose microscopic errors
compound catastrophically downstream. To enforce rigor, we introduce a
three-tiered validation protocol.

\paragraph{Tier 1: bitwise equality.}
Whenever \sys mimics the reference arithmetic and batch shape, the resulting
tensors must align flawlessly as identical bf16 bit patterns. The layer-major
replay trajectory reproduces the official rows bit for bit across all 63
network boundaries. The claim is batch-shape specific, since changing GEMM
shape may change reduction order. The reference \gdn{} kernel upcasts on
entry, and an explicit fp32 port matches its backward bitwise, establishing
the reference core semantics used below.

\paragraph{Tier 2: pre-cast core fidelity.}
Because our structured core intrinsically reorders operations, we mandate an
fp32 comparison immediately prior to the bf16 boundary cast, against autograd
through the explicit fp32 recurrence. Across all 47 recurrent layers, the
maximum observed probe error is capped at $1.4\times10^{-6}$; the operator
microbenchmark reports $3\times10^{-7}$ at the representative layer.

\paragraph{Tier 3: end-to-end self-noise.}
Over traversing numerous bf16 boundaries, benign reassociations naturally
manifest a rounding-scale discrepancy even when their pre-cast cores agree.
We empirically map this envelope using benign reassociations of the reference
itself and demand that \sys's drift remains strictly confined within it.
Furthermore, we mandate invariance in downstream scientific readouts, such as
top-$k$ overlap and rank correlation after the model's own normalization and
unembedding.

Our analyses confirm that independent rounding noise rapidly saturates at the
bf16 seam. At each block boundary the adjoint is cast to bf16, and two nearby
values either quantize to the same bin or differ by one ulp, so a relative
discrepancy $\delta$ transitions as
\begin{equation}
\delta'
\approx \sqrt{\delta\,\ulp_{\mathrm{bf16}}},
\qquad
\ulp_{\mathrm{bf16}}\approx 7.8\times10^{-3},
\label{eq:seam-law}
\end{equation}
which contracts toward a fixed point at the ulp scale. A $2\times10^{-6}$
seed predicts $1.2\times10^{-4}$ after one core-plus-cast against a measured
$1.9\times10^{-4}$, and across the complete chain the difference stabilizes
between $8\times10^{-3}$ and $2\times10^{-2}$. The reference's own benign
reassociation reaches $7.9\times10^{-3}$, and the 23-seam DeltaNet port falls
inside the envelope predicted by $\sqrt{23/63}$ depth scaling. This
seam-noise model is related to the dither view of low-precision rounding
\citep{croci2022stochastic}.

In stark contrast, a persistent per-core bias---such as that introduced by
fused training kernels---fails to decorrelate at the boundary cast. Instead,
once it exceeds the local quantization bin it is amplified according to the
conditioning of the reverse chain, measured here at approximately
$1.18\times$ per traversed recurrent core. Applying this factor to the fused
training backward's $1.6\times10^{-3}$ local discrepancy predicts a
shallow-boundary relative error near 4, consistent with the measured range
2.5--4.1; the same coefficient explains why the structured core's
$10^{-6}$-class residual grows only to the seam floor. This is a numerical
stability issue rather than a claim that fused kernels are unsuitable for
training: the tolerance required by a many-layer derivative instrument is
simply different \citep{higham2002,mixedprecision}. Consequently, any
computational path failing these tiers is explicitly excluded from the
estimator-preserving class, regardless of its apparent runtime advantages.

\section{Evaluation}
\label{sec:evaluation}

Our empirical evaluation is conducted on a single NVIDIA H200 (141~GiB)
utilizing PyTorch~2.7 from NGC~25.03 and Transformers~5.9. The main models
are Qwen3.5-4B ($d=2{,}560$; 24 \gdn{} and 8 attention blocks) and
Qwen3.6-27B ($d=5{,}120$; 47 \gdn{} and 16 attention blocks), with additional
ports to pure DeltaNet-1.3B and GLA-1.3B checkpoints. Prompts are frozen once
through the reference WikiText-103 loader at $T=128$ and reused verbatim
\citep{wikitext}. Each configuration receives one untimed warmup; ladder
entries are medians of three prompts with spread below 2\%, and \sys's
complete sweeps are 83.3, 83.6, and 85.0~s. CUDA events provide timings, TF32
is off, and roofline fractions use the measured 556~TFLOP/s bf16 peak
\citep{roofline}.

\paragraph{Operator-level amortization.}
Isolating a single recurrent core at layer 62 of the 27B model illuminates
the efficiency of our approach. While the cache application and fused
training backward both require 2.17~ms at $C=8$, expanding to $C=512$ renders
the cache 2.4$\times$ faster than the fused alternative, and 116$\times$
faster than the taped fp32 baseline used to define the reference core
semantics (Table~\ref{tab:operator}). The behavior is stable across layers 1,
24, and 62 within 3\%, and the measured slope predicts 14.4~s for the full
recurrent-core stage, close to the 15.7~s end-to-end measurement. The initial
17.3~ms build cost rapidly amortizes, representing a negligible 0.5\% of the
total core stage when processing 5,120 cotangents.

\begin{table}[t]
\centering
\small
\setlength{\tabcolsep}{3.0pt}
\begin{tabular}{@{}r r r r r r@{}}
\toprule
& \multicolumn{3}{c}{Time for $C$ cotangents (ms)}
& \multicolumn{2}{c}{Ratio / cache} \\
\cmidrule(lr){2-4}\cmidrule(l){5-6}
$C$ & cache & fused & taped fp32 & fused & taped \\
\midrule
8   & 2.17 & 2.17 & 76.3   & 1.0$\times$ & 35$\times$ \\
64  & 4.93 & 10.9 & 487.8  & 2.2$\times$ & 99$\times$ \\
256 & 17.0 & 38.7 & 1883.4 & 2.3$\times$ & 111$\times$ \\
512 & 32.4 & 79.0 & 3775.4 & 2.4$\times$ & 116$\times$ \\
\bottomrule
\end{tabular}
\caption{One recurrent core, three backward implementations. Cache build
takes 17.3~ms once per prompt and layer. Pre-cast error versus taped fp32 is
at most $3\times10^{-7}$ for the cache and approximately $1.6\times10^{-3}$
for the fused backward.}
\label{tab:operator}
\end{table}

\paragraph{End-to-end performance.}
On the 27B architecture, \sys compresses the released reference runtime from
336.1~s down to 83.6~s, a 4.02$\times$ acceleration. We measured the
estimator-preserving replay class to its memory limit: 336.1~s for the
released $B=8$ path; 333.7~s after removing the non-backward overheads;
295.3~s at $B=12$; out of memory at $B=16$; and 104.4~s after per-block
compilation at $B=8$ \citep{pytorch2}, with compilation at $B=12$ or $16$
also out of memory. Against that memory limit, \sys delivers a 1.25$\times$ single-prompt
speedup. Across the same 50 frozen prompts, \sys sustains
79.32~s per prompt against 111.5~s for the compiled preserving replay, a
1.40$\times$ speedup. Extrapolating those mean rates to 1,000 prompts gives
22.0 versus 31.0 GPU-hours. The
fused tuned replay reaches a similar runtime (81.9~s for one prompt, 80.24~s
over the corpus); the fidelity results below show why it is not the
appropriate semantic baseline at 27B.

\paragraph{Where the time remains.}
CUDA-event totals account for the 83.6~s runtime: MLP pullbacks consume
35.3~s at 542 of 556~TFLOP/s and 69.5\% of the FLOPs, the \gdn{} shell
17.4~s, the cached core apply 15.7~s, attention 10.2~s, and capture plus
compile 3.4~s. Two consequences follow. Replacing the graph-free shell with
per-tile taped replay raises the total to 158.5~s, a 1.9$\times$ penalty that
isolates the full-network schedule as a necessary part of the design. And
because the MLP pullback already runs at 97.5\% of the measured GEMM peak,
the only substantially optimizable stage left is the cache apply, which is
memory-bound against an approximately 4~s bandwidth floor: driving it to that
floor would improve end-to-end runtime by at most 1.16$\times$.

\begin{figure*}[t]
\centering
\includegraphics[width=\textwidth]{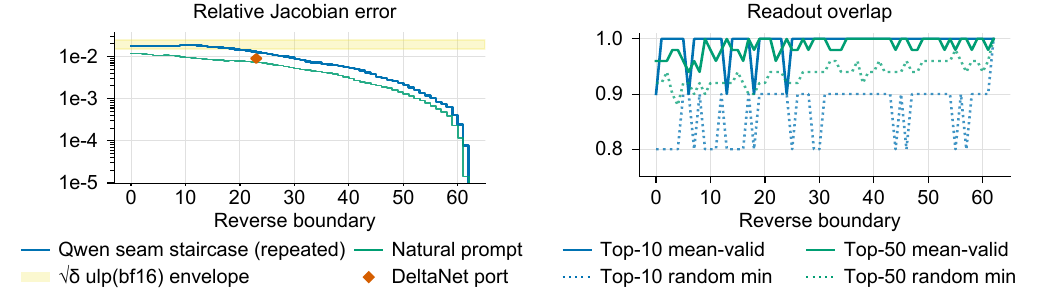}
\caption{Distance to a bitwise-anchored reference and downstream readout
invariance by reverse boundary. The matrix difference rises from the pre-cast
core scale to the measured bf16 seam-noise envelope, while top-10 and top-50
readouts remain stable. The DeltaNet port falls inside the independently
predicted depth-scaled envelope.}
\label{fig:fidelity}
\end{figure*}

\paragraph{Fidelity and readout invariance.}
Most importantly, \sys passes all three tiers of our validation contract on
the 27B architecture: the identical-arithmetic path is bitwise equal at all
63 boundaries for both prompt styles, pre-cast core probes stay below
$1.4\times10^{-6}$ across all 47 recurrent layers, and end-to-end rows remain
inside the reference reassociation envelope at every boundary. Despite
anticipated matrix-level discrepancies operating strictly at the bf16 seam
scale, the crucial downstream readouts remain stable (Figure~\ref{fig:fidelity}):
median top-10 overlap holds at 1.0, the minimum is 0.9, and Spearman
correlation never drops below 0.993; the natural-prompt control shows the
same pattern with a single cell at 0.8. A determinism control reproduces the
official matrix bitwise on different nodes, while a benign reassociation of
the reference produces the same matrix-distance scale as \sys. Conversely,
the fused backward implementation monotonically diverges to relative error
2.5--4.1 toward shallow boundaries, completely shattering top-10 overlaps at
the fourteen shallowest boundaries (registering 0.0) and inverting top-200
Spearman correlations to between $-0.73$ and $-0.80$. The conclusion is
kernel- and architecture-specific, not a blanket statement about fused
training kernels. Appendix~\ref{app:seamnoise} describes the controlled
error-injection experiments.

\paragraph{Architecture coverage.}
The complete system ports to a pure DeltaNet-1.3B checkpoint, where core
probes are at most $5.2\times10^{-7}$ and the end-to-end envelope lies inside
the $\sqrt{23/63}$ depth-scaled prediction of Section~\ref{sec:correctness}.
There the cache takes 5.20~s against 15.05~s for taped reference semantics
and 4.07~s for the best tuned replay; the DeltaNet fused backward is
internally fp32 and matches the taped path bitwise, so it stays inside the
preserving class and the regime boundary alone decides that comparison. For
GLA, the diagonal special case is certified end to end on a 1.3B
checkpoint---bitwise equal to the fp32 reference recurrence and within
$1.7\times10^{-7}$ of the production Triton kernel \citep{triton}---with the
schedule deliberately untuned, and RWKV-7 is transition-verified at the
installed call sites. These untuned ports explain the distance between
ceiling and measured speedup in the two 1.3B rows of Table~\ref{tab:regime}:
those systems are numerically validated, not performance tuned.

\paragraph{Optimal caching regime.}
Replay and \sys pay the same cost for MLPs, attention, and the non-recurrent
shell; they differ in one term. With $C$ cotangents, replay width $B$,
$L_{\mathrm{lin}}$ recurrent layers, $H$ heads, state $d_k\times d_v$, and
sequence length $T$, the removed work is
\begin{equation}
\Delta F
=
\left(\left\lceil\frac{C}{B}\right\rceil-1\right)
 c_{\mathrm{traj}}L_{\mathrm{lin}}THd_kd_v,
\label{eq:savings}
\end{equation}
and instantiating this model at the measured geometries reproduces the 31.47
and 27.55~PFLOP counters at 27B and the 2.04~PFLOP counter at 4B, including
the per-stage shares. The resulting frontier is precise
(Table~\ref{tab:regime}): caching reigns when there are thousands of
cotangents, substantial recurrent state dimensions, a high density of
recurrent layers, and a severely memory-bottlenecked preserving replay.
Longer context does not inherently improve the ratio---both schedules scale
linearly in $T$ for recurrent layers, and the model predicts a ceiling
decrease from 1.142 to 1.121 between $T=128$ and $T=2048$---while MLPs bound
the opportunity, since even a free recurrent backward would yield only a
moderate end-to-end gain at 27B. The decisive hardware axis is the replay
width $B$: when graph memory pins $B$ to eight, the redundancy term in
Equation~\ref{eq:savings} triples relative to the fused $B=24$ path.
At 4B the tuned replay reaches 6.4~s against 20.5~s for the cache, but that
path again rides the fused backward, uncertified at this scale. The
additional 4B width sweep in Appendix~\ref{app:negative} reports 11.48~s
for compiled taped replay at $B=32$ against 20.49~s for the cache
(Table~\ref{tab:ladder-supp}).

\begin{table}[t]
\centering
\small
\setlength{\tabcolsep}{4.0pt}
\begin{tabular}{@{}l r r r@{}}
\toprule
Checkpoint & FLOPs saved & Ceiling & Measured \\
\midrule
GLA-1.3B & 39.8\% & 1.66$\times$ & 0.11$\times$ \\
Qwen3.5-4B & 32.4\% & 1.48$\times$ & 0.31$\times$ \\
DeltaNet-1.3B & 24.0\% & 1.32$\times$ & 0.78$\times$ \\
Qwen3.6-27B & 12.5\% & 1.14$\times$ & 0.98$\times$ \\
\bottomrule
\end{tabular}
\caption{Single-prompt speedup ceiling from FLOP floors, and measured \sys
speedup over tuned replay. The high-ceiling ports are numerically validated
but not performance tuned; the 27B system receives the full optimization
effort. The 1.14$\times$ ceiling uses the fused replay, which is not
estimator preserving at 27B; against the admissible $B=8$ compiled taped
baseline the ceiling is 1.43$\times$, and \sys realizes 87\% of it.}
\label{tab:regime}
\end{table}

\section{Related Work}

While reverse-mode AD intrinsically formulates a reusable linear
pullback---and modern frameworks adeptly expose VJP closures, batching, and
shared tapes \citep{jax,baydin2018ad,multivjp,yolo}---\sys diverges by
contributing a highly specialized, model-specific representation. Crucially,
the compilation cost of this representation remains fundamentally decoupled
from the sheer volume of downstream queries. Its core algebra transposes
Green's-function sensitivity, chunked WY formulations, and semiseparable
recurrent structure---historically confined to forward training---into
fixed-primal, many-VJP workloads \citep{green1991,deltanet,gdn,mamba1,mamba2}; parallel
backpropagation and Jacobian-chain scheduling are complementary
\citep{bppsa,jacchain}. Randomized AD and variance-reduced sketching offer
alternatives \citep{rad,uoro,halko2011,hutchpp}, but our fixed-budget
analysis and measured spectra show why exact evaluation is preferable here. The target
workload connects to derivative-based interpretability
\citep{logitlens,tunedlens,hernandez,jacsae,grosse2023influence}, while the
correctness protocol builds on mixed-precision and rounding-error analysis
\citep{bfloat16,croci2022stochastic}.

\paragraph{Limitations and conclusion.}
The evaluation uses one H200 memory class, and end-to-end tuning is
concentrated on one hybrid family at two scales; DeltaNet is ported, GLA is
certified but untuned, and RWKV-7 is transition-verified. Bitwise claims
require fixed GEMM shapes and precision flags, and the 75.6-GiB operator
cache may require partitioning on smaller GPUs. The cache is fixed-primal, so
it is rebuilt for every prompt: the demonstrated reuse is across cotangents,
not across examples. The study is limited to prompt-local,
single-device differentiation. On the 27B model, the structured recurrent
operator and graph-free sweep reduce the fit from 336.1 to 83.6~s and
outperform the strongest estimator-preserving replay by 1.25--1.40$\times$.
The cost model identifies when the cache pays: recurrent reconstruction is
substantial and replay width is memory limited.

\section*{Acknowledgments}
Experiments used the Delta computing resource at the National Center for
Supercomputing Applications. Delta is supported by the National Science
Foundation under award OAC~2005572 and by the State of Illinois.

\bibliography{refs}

\clearpage
\appendix
\numberwithin{equation}{section}
\section{The Cotangent Cache, Formally}
\label{app:algorithm}

This appendix defines the cache factors $(W,Z,U)$ of the main paper,
gives build and apply pseudocode, derives cost and storage, and proves
equivalence to the sequential reverse recurrence. Everything here is the
algebra the released artifact executes; the storage formula reproduces the
measured resident cache to within bookkeeping.

\subsection{Setting and notation}

Fix one \gdn{} core and one head (all heads are independent; the
implementation batches them). Over positions $t=1,\dots,N$ the forward
recurrence on the matrix state $S_t\in\R^{d_k\times d_v}$ is
\begin{equation}
\label{eq:fwd}
\begin{aligned}
S_t &\;=\; A_t\,S_{t-1} \;+\; k_t\,\delta_t^{\top},\\
A_t &\;=\; \alpha_t\big(I-\beta_t k_tk_t^{\top}\big),\\
\delta_t &\;=\; \beta_t\big(v_t-\alpha_t S_{t-1}^{\top}k_t\big),
\end{aligned}
\end{equation}
with $\alpha_t=e^{g_t}\in(0,1]$, $\beta_t\in(0,1)$,
$\lVert k_t\rVert_2=1$, and output $o_t=S_t^{\top}q_t$. Note
$A_t=A_t^{\top}$. The primal cache stores, per position, the quantities
$q_t,k_t,v_t,g_t,\beta_t$ and the derived
$S_{t-1}$ (\texttt{hprev}), $\alpha_tS_{t-1}$ (\texttt{hdecay}),
$r_t=v_t-\alpha_tS_{t-1}^{\top}k_t$ (\texttt{residual}),
$\delta_t$, and $S_t$ (\texttt{h}).

Given output cotangents $\{\bar o_t\}_{t=1}^{N}$ (one set per cotangent
seed; the cache applies to any batch $\numseeds$ of them jointly), the
sequential reverse recurrence maintains the state adjoint
$\bar S_t=\partial\mathcal L/\partial S_t$ and computes the five input
cotangents. Differentiating \eqref{eq:fwd}:
\begin{equation}
\label{eq:seqrev}
\begin{aligned}
\bar S_t &\mathrel{{+}{=}} q_t\,\bar o_t^{\top}\\
\bar\delta_t &= \bar S_t^{\top}k_t,
\qquad dv_t=\beta_t\bar\delta_t\\
d\beta_t &= \langle\bar\delta_t,\,r_t\rangle\\
dk_t &= \bar S_t\,\delta_t \;-\; \alpha_tS_{t-1}\,(\beta_t\bar\delta_t)\\
dq_t &= S_t\,\bar o_t\\
dg_t &= \alpha_t\,\big\langle
(I-\beta_tk_tk_t^{\top})\bar S_t,\;S_{t-1}\big\rangle_F\\
\bar S_{t-1} &= A_t\,\bar S_t
\end{aligned}
\end{equation}
The first line is the source injection from $o_t=S_t^{\top}q_t$; the last
is the adjoint transition, using $A_t=A_t^{\top}$.
Replay executes \eqref{eq:seqrev} once per carried cotangent bundle. The
cache eliminates the sequential dependence entirely.

\subsection{The factors}

Unrolling the adjoint transition gives the discrete Green's representation
\begin{equation}
\label{eq:greenrep}
\begin{aligned}
\bar S_t &\;=\; \sum_{j\ge t}\Big(\textstyle\prod_{s=t+1}^{j}A_s\Big)
q_j\,\bar o_j^{\top}
\;=\;\sum_{j\ge t} w_{t,j}\,\bar o_j^{\top},\\
w_{t,j} &\;:=\;\Big(\textstyle\prod_{s=t+1}^{j}A_s\Big)q_j\;\in\;\R^{d_k},
\end{aligned}
\end{equation}
where the product is the identity when $j=t$. Every seed-dependent
quantity in \eqref{eq:seqrev} is linear in $\bar S_t$, hence expressible
through the seed-\emph{independent} kernels
\begin{equation}
\label{eq:wzu}
\begin{aligned}
W[t,j] &= w_{t,j},
\qquad Z[t,j]=k_t^{\top}w_{t,j},\\
U[t,j] &= S_{t-1}^{\top}\big(I-\beta_tk_tk_t^{\top}\big)\,w_{t,j}
\;\in\;\R^{d_v},
\end{aligned}
\end{equation}
Each factor is defined for $j\ge t$.

\begin{algorithm}
\raggedright
\textbf{Build} (once per prompt per layer; output $W,Z,U$):
\begin{enumerate}[leftmargin=1.6em,itemsep=0pt,topsep=1pt]
\item $W[t,t]\leftarrow q_t$ for all $t$.
\item For $t=N{-}1$ down to $1$, for all $j>t$ in one batched update:
$W[t,j]\leftarrow
\alpha_{t+1}\big(W[t{+}1,j]-\beta_{t+1}\,
(k_{t+1}^{\top}W[t{+}1,j])\,k_{t+1}\big)$.
\item $Z[t,j]\leftarrow k_t^{\top}W[t,j]$;\quad
$U[t,j]\leftarrow S_{t-1}^{\top}W[t,j]
-\beta_t\,Z[t,j]\,\big(S_{t-1}^{\top}k_t\big)$.
\end{enumerate}
\textbf{Apply} (any batch of $\numseeds$ cotangent sets
$\bar o\in\R^{\numseeds\times N\times d_v}$; five dense contractions):
\begin{enumerate}[leftmargin=1.6em,itemsep=0pt,topsep=1pt]
\item $\bar\delta_t=\sum_{j\ge t}Z[t,j]\,\bar o_j$;\quad
$dv_t=\beta_t\bar\delta_t$;\quad
$d\beta_t=\langle\bar\delta_t,r_t\rangle$.
\item $m_{t,j}=\langle\bar o_j,\delta_t\rangle$ (temporal Gram);\quad
$dk_t=\sum_{j\ge t}W[t,j]\,m_{t,j}
-\alpha_tS_{t-1}(\beta_t\bar\delta_t)$.
\item $dq_t=S_t\,\bar o_t$;\qquad
$dg_t=\alpha_t\sum_{j\ge t}\langle\bar o_j,\,U[t,j]\rangle$.
\end{enumerate}
\caption{Cotangent-cache build and apply for one \gdn{} core.
The build is seed-free; the apply contains no sequential recurrence ---
every step is a batched GEMM or elementwise map over the seed axis.}
\label{alg:cache}
\end{algorithm}

\begin{proposition}[Exactness]
\label{prop:cache-exact}
For every cotangent set, the apply phase of Algorithm~\ref{alg:cache}
computes the same five input cotangents as the sequential reverse
recurrence \eqref{eq:seqrev}, as an identity of real arithmetic.
\end{proposition}

\begin{proof}
Induction on $t$ descending gives \eqref{eq:greenrep}: at $t=N$ the sum is
the single injection $q_N\bar o_N^{\top}$; the step
$\bar S_{t-1}=A_t\bar S_t+q_{t-1}\bar o_{t-1}^{\top}$ maps
$\sum_{j\ge t}w_{t,j}\bar o_j^{\top}$ to
$\sum_{j\ge t}(A_tw_{t,j})\bar o_j^{\top}+q_{t-1}\bar o_{t-1}^{\top}$,
matching the definition of $w_{t-1,j}$ (step 2 of the build computes
exactly $A_{t+1}w_{t+1,j}$ using $\lVert k\rVert$-normalized
$k_{t+1}$). Substituting \eqref{eq:greenrep} into \eqref{eq:seqrev}:
$\bar\delta_t=\bar S_t^{\top}k_t=\sum_j(k_t^{\top}w_{t,j})\bar o_j
=\sum_jZ[t,j]\bar o_j$;
$\bar S_t\delta_t=\sum_jw_{t,j}(\bar o_j^{\top}\delta_t)
=\sum_jW[t,j]m_{t,j}$;
and $\langle(I-\beta_tk_tk_t^{\top})\bar S_t,S_{t-1}\rangle_F
=\sum_j\bar o_j^{\top}S_{t-1}^{\top}(I-\beta_tk_tk_t^{\top})w_{t,j}
=\sum_j\langle\bar o_j,U[t,j]\rangle$, using symmetry of the projector.
The $dq$, $dv$, $d\beta$ lines are verbatim. Each equality is a finite
reassociation of the same sums; in floating point the two sides therefore
agree to reduction-reassociation error, which is what the pre-cast probes
of the main paper measure ($\le1.4\times10^{-6}$ on production
adjoints).
\end{proof}

\begin{remark}[Stability]
$\alpha_t\le1$ and, since $\lVert k_t\rVert=1$ and $\beta_t\in(0,1)$,
$\lVert A_t\rVert_2=\alpha_t\max(1,|1-\beta_t|)\le1$: the transition
products in \eqref{eq:greenrep} are non-expansive, so
$\lVert w_{t,j}\rVert\le\lVert q_j\rVert$ uniformly. The build neither
amplifies nor requires compensated accumulation; this is the same
contractivity that makes the forward recurrence stable.
\end{remark}

\subsection{Cost and storage}

Let $H$ be heads per layer. The build's dominant step is the $W$
recursion: $O(HN^2d_k)$ flops and one $O(HN^2d_kd_v)$ contraction for
$U$; storage is
$HN^2(d_k+d_v+1)$ floats per layer. At the 27B geometry
($H{=}16$, $N{=}128$, $d_k{=}128$, $d_v{=}384$, 47 layers, fp32) this is
$6.3$~GiB for $W$, $18.8$~GiB for $U$, and $0.05$~GiB for $Z$:
$25.2$~GiB, matching the measured $26.6$~GiB resident factor cache (the
remainder is per-position primals). Build time is $17.3$~ms per layer
measured (main paper, operator microbenchmark). The apply costs
$O\big(\numseeds HN^2(d_k{+}d_v)\big)$ per layer with GEMM constants and
no sequential dependence; its measured slope, $0.060$~ms per cotangent
per layer, extrapolates to $14.4$~s for the full extraction against
$15.7$~s measured end to end (the main paper). Because the
factors are dense in $(t,j)$ only over the causal triangle and $N$ is the
(short) prompt length, quadratic-in-$N$ storage is benign here; for long
contexts the same algebra admits block-banded evaluation in temporal
chunks, which is how the engine already reconstructs $S_t$ on the fly
(chunk 16) for the $dq$ term.

\subsection{Family specializations}

DeltaNet is \eqref{eq:fwd} at $g\equiv0$ ($\alpha_t=1$): the build drops
the decay scaling and nothing else changes. GLA removes the rank-one term
($\beta$ absent, $A_t=\mathrm{Diag}(e^{g^k_t})$ per channel): $w_{t,j}$
becomes an elementwise cumulative product of gates times $q_j$, $W$ needs
no recursion, and $U$ reduces to gate-weighted state contractions ---
the degenerate case certified in the main paper. RWKV-7's
$\mathrm{Diag}+\mathrm{rank}$-1 transition uses the general recursion
with $(a_t,b_t)$ supplied by its shell.

\section{Proofs and Derivations}
\label{app:proofs}

\subsection{The two-sided contraction identity}

Index the token-level Jacobian by (target position, source position) blocks:
$M_\ell[p',p]=\partial h_L[p']/\partial h_\ell[p]\in\R^{\dmodel\times\dmodel}$,
$p,p'\in V$, $|V|=P$. By definition
$\J_\ell=\tfrac1P\sum_{p,p'}M_\ell[p',p]$, i.e.
$\J_\ell=\tfrac1P(\mathbf 1_P^{\top}\!\otimes I)\,M_\ell\,(\mathbf
1_P\!\otimes I)$. A reverse pass seeded with cotangent $e_i$ at
\emph{all} target positions computes $(\mathbf 1_P^{\top}\!\otimes
e_i^{\top})M_\ell$ for every $\ell$ simultaneously; averaging the source
blocks applies the right factor. Hence one backward yields one exact row of
every layer's $\J_\ell$, and no computed entry of $M_\ell$ is discarded.

The optimality statement must be model-relative, and we state it that way.
Call an algorithm \emph{oracle-access} if its only interaction with the
network is through black-box pullback sweeps, each carrying a bundle of
cotangents through the full reverse chain, with no reuse of
primal-dependent intermediates across sweeps. This is the model that
taped AD, its batched variants, and fused-kernel replay all inhabit.
Within it, two bounds hold. (i)~\emph{Output bound}: producing the dense
$\J_\ell\in\R^{\dmodel\times\dmodel}$ for all $L$ layers requires writing
$\Omega(L\dmodel^2)$ entries, which position-summed row enumeration
attains without waste by the identity above. (ii)~\emph{Sweep bound}:
each oracle sweep yields at most $B$ linearly independent output
directions, so $\lceil \dmodel/B\rceil$ sweeps are necessary, and the
reference schedule attains this count. The model deliberately excludes
sharing primal-dependent transition quantities across sweeps; cotangent
caching is exactly an exit from the oracle model through that door, and
the main paper's saving model quantifies the one term the exit
removes. The bounds therefore delimit every schedule that treats the
backward map as a black box; they do not (and could not) bound schedules
that reify the map as a data structure.

\emph{Forward-mode dual.} Seeding tangents $t$ at all valid source
positions of layer $\ell$ and summing output tangents over valid targets
yields $P\,\J_\ell\,t$ exactly (verified $2.4\times10^{-7}$). But a JVP
sweep costs $\approx\!2\times$ a forward (both factor multiplications)
versus $\approx\!1.02\times$ for the parameter-frozen VJP, and a tangent
seeded at layer $\ell$ traverses only blocks $\ge\ell$ yet serves only
layer $\ell$, while one VJP serves all $L$ layers. For all-layer
extraction, forward mode loses by $\Theta(L)$; mixed schedules interpolate
and never win (the VJP already achieves the lower bound above).

\subsection{Fixed-budget invariance of sketching}

Let $Q\in\R^{\dmodel\times k}$ have Haar-orthonormal columns, fresh per
prompt, let $P=QQ^{\top}$, and let the sketch of prompt $p$ be
$\widehat J_p=\tfrac{\dmodel}{k}PJ_p$ (unbiased since
$\E[\tfrac{\dmodel}{k}P]=I$). The projector error constant is exact and
requires only $P^2=P$ and isotropy: since
$\big(\tfrac{\dmodel}{k}P-I\big)^2
=\big(\tfrac{\dmodel^2}{k^2}-\tfrac{2\dmodel}{k}\big)P+I$ and
$\E P=\tfrac{k}{\dmodel}I$,
\[
\begin{aligned}
\E\,\fro{\tfrac{\dmodel}{k}PJ - J}^2
&\;=\;\mathrm{tr}\Big[J^{\top}\,\E\big(\tfrac{\dmodel}{k}P-I\big)^2\,J\Big]\\
&\;=\;\frac{\dmodel-k}{k}\,\fro{J}^2,
\end{aligned}
\]
exactly, for every fixed $J$.
Non-projector probes (i.i.d.\ Gaussian; Rademacher) share the mean of
$\tfrac{\dmodel}{k}P$ but have strictly larger second moment along every
direction, hence strictly larger error: the Monte-Carlo-verified ordering
Haar $<$ Rademacher $<$ Gaussian. Averaging $N$ independent prompts and decomposing
$J_p=\Jbar+\Delta_p$ with $\E\Delta_p=0$, $\E\fro{\Delta_p}^2=\Delta^2$:
\[
\begin{aligned}
\E\,\fro{\widehat{\Jbar}-\Jbar}^2
&=\frac{1}{N}\Big[\underbrace{\Delta^{2}}_{\text{prompt}}
+\underbrace{\tfrac{\dmodel-k}{k}\,\E\fro{J_p}^{2}}_{\text{probe}}\Big]\\
&=\frac{k\,\Delta^{2}+(\dmodel-k)\,\E\fro{J_p}^{2}}{\mathcal{B}},
\end{aligned}
\]
using $\mathcal B=Nk$. Monotonicity in $k$ follows from
$\Delta^2\le\E\fro{J_p}^2$ (Pythagoras:
$\E\fro{J_p}^2=\fro{\Jbar}^2+\Delta^2$). With an \emph{oracle} control
variate (probing $J_p-\Jbar$), the probe-noise energy is exactly
$\Delta^2$, giving
$\mathrm{MSE}=\big[k\Delta^2+(\dmodel-k)\Delta^2\big]/\mathcal B
=\dmodel\Delta^{2}/\mathcal B$, independent of $k$. The implementable
running mean probes $J_p-\widehat{\Jbar}_{p-1}$ instead; it remains
unbiased (martingale argument), and its probe-noise energy is
$\Delta^2+\E\fro{\widehat{\Jbar}_{p-1}-\Jbar}^2=\Delta^2(1+O(1/p))$, so
summing over prompts,
$\mathrm{MSE}=\tfrac{\dmodel\Delta^{2}}{\mathcal B}\,
\big(1+O(\tfrac{\log N}{N})\big)$: the $k$-independence is exact for the
oracle variate and holds up to a vanishing correction for the
implementable one. Deflation with $r$
exact directions capturing energy fraction $\rho(r)$ removes that fraction
from the probe-noise term at per-prompt cost $r$, giving
the deflated-sketch ceiling reported in the main paper. \hfill$\square$

Monte-Carlo verification: the variance ordering Haar $<$ Rademacher $<$
Gaussian and the Haar constants were confirmed to $1\%$; two practitioner
traps documented in Appendix~\ref{app:negative} (probe reuse across prompts;
antithetic pairs) follow from the same moments.

\subsection{The dithering contraction}

Let $x,x'$ be fp32 vectors with elementwise relative discrepancy
$\delta\ll\ulp$, quantized by round-to-nearest to bf16. Elements whose
values fall in the interior of a quantization bin round identically; those
within $\delta|x|$ of a bin boundary --- a fraction $\approx\delta/\ulp$
--- may round one ulp apart, contributing squared error
$(\ulp\,|x|)^2$. Hence
\[
\begin{aligned}
\E\,\frac{\lVert Q(x)-Q(x')\rVert^2}{\lVert x\rVert^2}
&\;\approx\;\frac{\delta}{\ulp}\cdot\ulp^{2}
\;=\;\delta\,\ulp\\
&\;\Longrightarrow\;
\delta'\approx\sqrt{\delta\,\ulp},
\end{aligned}
\]
a contraction toward $\delta^\ast=\ulp$ from below (and no expansion from
above). Downstream linear mixing preserves scales, so per traversed seam
the discrepancy climbs the square-root staircase until saturating at ulp
scale; with bf16's $\ulp\approx 2^{-7}$ this predicts the observed
first-boundary value ($\sqrt{2\times10^{-6}\cdot7.8\times10^{-3}}
\approx1.2\times10^{-4}$ vs.\ measured $1.9\times10^{-4}$) and the
saturation plateau ($8\times10^{-3}$--$2\times10^{-2}$).

\section{Seam Noise: Experimental Detail}
\label{app:seamnoise}

\paragraph{Discriminator protocol} All four row sets ($8$ gate rows
$\times$ 63 boundaries $\times\,\dmodel$) are produced within one job per
mode from the same batch-8 capture on the same GPU: (i) taped replay with
the bf16-seam oracle; (ii) the same with the explicit fp32 core; (iii) the
chunk-bridge closed form; (iv) the cotangent-cache closed form. Pairwise
per-boundary relative Frobenius distances are computed offline from the
persisted artifact. The bitwise-equal pair (i)$\equiv$(ii) is the control:
it proves the harness introduces no drift of its own, so all nonzero
distances are properties of the compared arithmetic, not of the pipeline.

\paragraph{Drift profile} Drift grows monotonically along the reverse
sweep: $0$ at the first (attention) boundary, $1.9\times10^{-4}$ after the
first recurrent core-plus-seam, $3.2\times10^{-3}$ mid-stack,
$8\times10^{-3}$ median, $2.0\times10^{-2}$ maximum at the deepest
boundaries --- the square-root staircase of the seam-noise law with
saturation at ulp scale. The reference's self-noise under batch-shape
reassociation (rows recomputed at $\numseeds{=}64$ vs.\ the batch-8
oracle, identical mathematics) shows the same profile and the same median
($7.9\times10^{-3}$), which is the operational meaning of ``floor'': our
implementations are exactly as far from the reference as the reference is
from itself under a benign change no one would call an approximation.

\paragraph{Controlled error injection} We validated both regimes by
injecting calibrated perturbations at every recurrent core's output
adjoint (pre-cast), on the production 27B sweep, and measuring the
per-boundary drift against an uninjected baseline.
\emph{Random} (fresh Gaussian, relative scale $\delta$): for
$\delta\in\{10^{-6},10^{-4},10^{-3}\}$, three decades apart, the
profiles saturate at statistically the same floor
($\mathrm{p50}=7.9$--$8.4\times10^{-3}$, $\max=1.9$--$2.2\times10^{-2}$),
confirming that the floor is an attractor independent of the seed
magnitude. \emph{Systematic} (uniform scaling $1{+}\delta$ per core):
the fitted per-core gain over the monotone region is $1.13$--$1.17$
across all runs, confirming the $1.18$ coefficient inferred from real
implementations; but the uniform perturbation does \emph{not} escape to
$O(1)$ --- it too is absorbed at the floor, because a sub-ulp coherent
shift is re-quantized at every seam before the gain can compound it out
of the dither basin. The escape observed for the fused kernel
(the main paper) therefore requires \emph{structured}
per-element error, with a heavy tail exceeding the quantization bin ---
which is what a reassociated low-precision kernel produces and a uniform
bias does not. The two regimes are thus a threshold-and-structure
phenomenon: the seam floor protects against everything inside the
quantization basin, and only structured error that punches through the
bins rides the adjoint gain.

\paragraph{A misdiagnosis the floor caused} We misread the floor before
we had named it, and the episode illustrates why pre-cast probes matter. Act one: the
structured paths' $8\times10^{-3}$ end-to-end drift was initially
read as evidence of an invalid oracle, then --- after the oracle was proven
bitwise-valid --- as a possible linearization-point bug in the cache build;
a plausible patch (re-normalizing cached $q/k$ in fp32) was tested and made
the certified forward-reconstruction canary \emph{worse} by $20\times$,
refuting the diagnosis experimentally. Act two: the pairwise discriminator
above then isolated independent-noise-plus-dither as the true mechanism,
and per-core pre-cast probes at every layer ($10^{-6}$--$10^{-7}$)
certified that no implementation bug existed to find. Both acts are
reproducible from the persisted artifacts; we keep them in the record
because the failure mode --- treating sub-ulp end-to-end drift as a
correctness signal in a bf16 pipeline --- is, we suspect, common.

\section{Negative Results}
\label{app:negative}

We record, with measurements, the attractive ideas that do not work; each
cost us or would cost a practitioner real time.

\begin{figure}[t]
\centering
\includegraphics[width=\columnwidth]{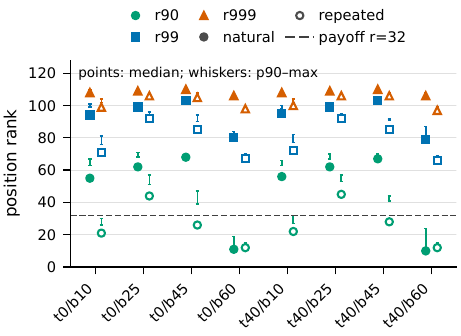}
\caption{\textbf{Adjoint position-ranks refuse compression.} Per-boundary
median $r_{90}/r_{99}/r_{999}$ (whiskers: p90--max) of per-seed adjoint
singular spectra, natural vs.\ repeated prompts, against the $r{=}32$
payoff line.}
\label{fig:adjranks}
\end{figure}

\paragraph{Adjoint position-rank compression} The resident adjoint slab
(the main paper) invites compression along the position axis: if
per-seed adjoints $[\,P\times\dmodel\,]$ were low-rank in $P$, the sweep's
GEMMs could run in factored form at guaranteed error. They are not. On
production sweeps we dumped full fp32 adjoint tiles at four depths and two
seed tiles and computed per-seed singular spectra
(Fig.~\ref{fig:adjranks}). On a natural-text prompt, the median rank
needed to capture $99\%$ of adjoint energy is $79$--$103$ of $P{=}128$ (a
repeated-text prompt, the favorable case, still needs $66$--$92$), versus
$\le 32$ for the factorization to pay at the targeted $2.5\times$. The
structure that does exist is a spike --- median top-1 singular share
$82\%$, $r_{90}\!\approx\!10$ --- with a heavy tail that certified
truncation cannot cross. The route is ruled out for exact tiers, robustly
across
prompt styles; the spike is a hint for \emph{statistical} compression of
deviations, which the main paper then independently bounds at
$2\times$.

\paragraph{Probe reuse across prompts} Sharing one probe basis across
prompts makes the sketch error a \emph{common} term that population
averaging never attenuates: the estimate converges to
$\tfrac{\dmodel}{k}QQ^{\top}\Jbar$, with an $O(1)$ floor
$\fro{(\tfrac{\dmodel}{k}QQ^\top-I)\Jbar}$. Probes must be fresh per
prompt (grouped sharing with per-group averaging is the workable
compromise for compressed storage).

\paragraph{Antithetic probes} The sketch $v\mapsto v(J^{\top}v)^\top$
is \emph{even} in $v$: the pair $(v,-v)$ yields bitwise-identical
estimates, so antithetic sampling exactly halves the effective probe count
at equal cost. Quasi-Monte-Carlo probe sets inherit the problem;
orthogonalization (already in the Haar construction) captures the entire
available gain.

\paragraph{Forward-mode and hybrid schedules} The column dual is exact but
loses by $\Theta(L)$ for all-layer extraction (Appendix~\ref{app:proofs});
measured, the multi-layer random-tangent variant needs $\sim\!L\dmodel$
sweeps for target accuracy --- two to three orders beyond reverse mode.
Fused-attention kernels additionally lack forward-AD rules in current
frameworks, forcing math-backend fallbacks that erase residual appeal.

\paragraph{Na\"ive Nystr\"om completion} $\Jbar$ is far from symmetric;
plain Nystr\"om reconstruction from row sketches is invalid. Generalized
(two-sided) variants require column sketches --- obtainable in principle by
double-backward --- but serve only lossy compression of the deliverable,
not the unbiased population estimate, and we do not use them.

\paragraph{Compensated tensor-core rewrite of the cache apply} The
cache-apply stage's $14$~TFLOP/s (Table~\ref{tab:anatomy-supp}) invites the
obvious fix: our exactness pins disable TF32, so the GEMM-shaped
contractions run on CUDA cores, and a 3-pass compensated TF32 scheme
(hi/lo splitting; residual $8.3\times10^{-7}$ on real production
adjoints --- comfortably inside the $10^{-6}$ probe class) should move
them to tensor cores at $\sim\!400$~TFLOP/s. Implemented and certified,
it \emph{loses}: $29.9$~s against legacy's $15.7$, with all gates green.
At these shapes ($\le\!256$-row tiles, per-chunk factors) the tripled
GEMM launches, the hi/lo HBM round-trips, and the streamed low-order
factors cost more than tensor cores save --- the stage is launch- and
traffic-bound, not GEMM-bound, and pre-splitting the $26.6$~GiB static
factors adds a memory burden a 141-GiB device cannot absorb at full slab
width. The measured conclusion sharpens the main paper: the
remaining headroom is reachable only by a fused kernel that keeps
factors in SRAM across the seed dimension, not by re-routing the
existing operator graph.

\paragraph{The 4B regime boundary} The additional width sweep
(Table~\ref{tab:ladder-supp}) measures compiled taped AD at
$B{=}16$ takes $12.69$~s and at $B{=}32$ takes $11.48$~s, while $B{=}64$
exhausts the 141-GiB device. The cache's $20.49$~s is therefore
$1.79\times$ slower than the fastest measured estimator-preserving replay
at this scale. Both scales are memory-capped, but the cap differs relative
to the number of cotangents. The 27B replay at $B{=}8$ uses 640 batches; the
4B replay at $B{=}32$ uses 80. Subtracting each initial state reconstruction
leaves 639 versus 79 repeats, the redundancy term in
Equation~\ref{eq:savings}. Backward-map caching is worth its fixed costs when the admissible
replay width is small relative to $C$, not merely when memory is tight.

\paragraph{Checkpoint-tax folklore} On NVMe-backed nodes the reference's
per-prompt synchronous checkpointing and CPU accumulation cost $1$--$3\%$
(Table~\ref{tab:ladder-supp}), not the double-digit share suggested by
slow-storage anecdotes. The tax is real on network filesystems; on modern
local storage the levers that matter are batching, kernels, and
compilation.

\section{Reproducibility and Measurement Discipline}
\label{app:repro}

\paragraph{Environment} One NVIDIA H200 (141~GiB) per job; NGC PyTorch
25.03 container (PyTorch 2.7, CUDA 12.8); Transformers 5.9; matmul
precision \texttt{highest} with TF32 disabled wherever fp32 semantics are
asserted. Measured bf16 GEMM peak used for roofline accounting:
$556$~TFLOP/s (device benchmark, median of steady-state sweeps).

\paragraph{Frozen corpus} All fitting measurements share one prompt list,
materialized once through the reference loader (WikiText-103-raw-v1,
train split, first records with $\ge 600$ stripped characters, tokenized
to $T{=}128$) and stored as a JSON artifact with provenance recorded in
every run log. This removes dataset-library version drift from the
comparison surface entirely --- during this work, the data-library
dependency proved unresolvable inside the fixed container, and the frozen
artifact is both the fix and the better experimental practice.

\paragraph{Timing protocol} One untimed warmup prompt per configuration;
timed prompts measured by CUDA-event-bracketed stages plus wall-clock
totals; ladder entries are per-prompt medians of three prompts
(cross-prompt spread $<2\%$); the structured engine's headline is the
median of three complete $5{,}120$-seed sweeps ($83.30$, $83.62$,
$85.01$~s), each gated independently, with per-prompt time
prompt-independent by construction across prompt styles and tile widths.
All logs are JSON-lines with every gate, probe, tolerance, and stage
timing recorded; every number in this paper is extractable from a
persisted log or artifact by the analysis scripts shipped with the code.

\paragraph{Corpus-scale timing protocol} The corpus measurement of
the main paper runs each engine once over the same first 51
materialized prompts of the frozen corpus (prompt 0 as untimed warmup,
prompts 1--50 timed individually), same allocator configuration
(\texttt{expandable\_segments}) on both sides, CUDA-event-free wall
timing per prompt with a device synchronize at each boundary. The
\sys{} loop runs ungated (its exactness on a WikiText prompt was
separately evidenced by a prompt-local eager-autograd gate --- worst row
distance $1.82\times10^{-2}$, inside the $3\times10^{-2}$ envelope ---
and end to end by the main paper); gating inside the timing
loop is disabled because the eager reference's fused-kernel workspace
does not release and contaminates subsequent prompts' memory headroom.
Both engines show zero drift across the 50 prompts (\sys{} $0.0\%$,
\fullfast{} $-0.5\%$), so per-prompt rates extrapolate linearly in
corpus size. The exact-class champion replicates across scheduler
partitions and nodes: two independent single-prompt-protocol runs of the
compiled $B{=}8$ taped configuration measure $104.38$ and
$104.42$~s/prompt ($0.04\%$ apart), and two independent corpus runs
measure medians of $111.27$ ($N{=}25$) and $111.46$~s ($N{=}50$,
drift $-0.01\%$), $0.17\%$ apart.

\paragraph{Gate inventory} Per production run: capture replica audit
(bitwise, batch-8); 63-boundary bitwise gate vs.\ reference rows
(Tier 1); fp32-oracle bitwise identity with branch-execution counters;
per-layer pre-cast core probes (Tier 2; thresholds set from measured
ceilings with $\ge 7\times$ headroom, never below measurement); seam-noise
envelope on end-to-end rows with the measured self-noise reference
(Tier 3); estimand-class diagnostic vs.\ official rows. A run is reported
only if every asserted gate passes; the two prompt styles (repeated,
natural) are certified independently.

\paragraph{Statistical campaign} Deviation spectra: 800-prompt fit at 4B
($6.33$~s/prompt), exact per-prompt Jacobians retained for the first 128
prompts at layers $\{6,12,18,24,30\}$ in fp32; row/column deviation
second-moment eigenspectra computed streaming; milestone lenses saved at
$N\in\{25,50,100,200,400,800\}$. The analysis script self-tests on
synthetic planted-structure data (recovers planted $\rho$ within $\pm0.005$
and the $1/\sqrt{N}$ saturation law) before touching real dumps.

\paragraph{Artifacts} The reproducibility package contains the extraction
engine (capture, caches,
single-sweep driver, gates), the ladder harness with its config matrix,
the spectra/saturation campaign and analysis, the seam-noise discriminator,
the adjoint-spectrum tooling behind Appendix~\ref{app:negative}, CPU
self-tests for every analytic component (bitwise or $10^{-6}$-level
against autograd on identical fp32 graphs), and the frozen corpus and
per-run JSON logs sufficient to regenerate every table.

\onecolumn
\section{Additional Tables and Figures}
\label{app:exhibits}

\begin{center}
\begin{minipage}{0.96\textwidth}
\centering
\small
\setlength{\tabcolsep}{2.6pt}
\begin{tabular}{@{}llll@{}}
\toprule
Architecture & Transition $A_t$ & Diagonal & Rank-one\\
\midrule
\gdn{}~\citep{gdn} & $\alpha_t(I-\beta_t k_tk_t^\top)$ & $\alpha_t I$ & $-\alpha_t\beta_t k_tk_t^\top$\\
DeltaNet~\citep{deltanet} & $I-\beta_t k_tk_t^\top$ & $I$ & $-\beta_t k_tk_t^\top$\\
GLA~\citep{gla} & $\mathrm{Diag}(e^{g^k_t})$ & $e^{g^k_t}$ & ---\\
RWKV-7~\citep{rwkv7} & $\mathrm{Diag}(e^{w_t})+b_ta_t^\top$ & $e^{w_t}$ & $b_ta_t^\top$\\
\bottomrule
\end{tabular}
\captionof{table}{The low-rank-update family; classifications verified against
the installed reference kernels' source.}
\label{tab:family-supp}
\end{minipage}
\end{center}

\begin{center}
\begin{minipage}{0.96\textwidth}
\centering
\small
\setlength{\tabcolsep}{2.2pt}
\begin{tabular}{@{}llrrrr@{}}
\toprule
Model & Config & s/prompt & Speedup & HBM & Roofline\\
\midrule
\multirow{11}{*}{4B}
 & reference & 76.02 & $1.00\times$ & 21.3 & 4.8\%\\
 & \;+ no ckpt/CPU tax & 73.62 & $1.03\times$ & 22.0 & 5.0\%\\
 & \;+ dim-batch 16 & 45.64 & $1.67\times$ & 34.4 & 8.1\%\\
 & \;+ dim-batch 32 & 40.27 & $1.89\times$ & 60.6 & 9.2\%\\
 & \;+ per-block compile & 22.04 & $3.45\times$ & 29.4 & 16.6\%\\
 & \;+ compile, $B{=}16$ & 12.69 & $5.99\times$ & 51.0 & 29.0\%\\
 & \;+ compile, $B{=}32$ & \tabemph{11.48} & \tabemph{$6.62\times$} & 93.4 & 32.3\%\\
 & \;+ compile, $B{=}64$ & \textbf{OOM} & --- & --- & ---\\
 & \;+ fused kernel bwd & 18.56 & $4.10\times$ & 12.5 & 19.8\%\\
 & \fullfast{} (all) & 6.40 & $11.87\times$ & 22.3 & 57.8\%\\
 & \sys{} (certified) & 20.49 & $3.71\times$ & 39.1 & 17.7\%\\
\midrule
\multirow{4}{*}{27B}
 & reference & 336.06 & $1.00\times$ & 92.2 & 16.7\%\\
 & \;+ no ckpt/CPU tax & 333.70 & $1.01\times$ & 98.4 & 16.9\%\\
 & \fullfast{} (all) & 81.85 & $4.11\times$ & 102.6 & 69.2\%\\
 & \sys{} (certified) & \tabemph{83.62} & \tabemph{$4.02\times$} & 135.8 & 59.2\%\\
\bottomrule
\end{tabular}
\captionof{table}{Full component-isolated ladder (per-prompt medians of three;
HBM in GiB; roofline vs.\ each path's own FLOP model at 556 TFLOP/s).
\fullfast{} rides the fused backward and does not preserve the
estimator at 27B (Section~\ref{sec:evaluation}). Compiled taped replay
at $B{=}32$ is the fastest estimator-preserving configuration tested at 4B
($11.48$~s); $B{=}64$ exhausts the device.}
\label{tab:ladder-supp}
\end{minipage}
\end{center}

\begin{center}
\begin{minipage}{0.96\textwidth}
\centering
\small
\setlength{\tabcolsep}{5.0pt}
\begin{tabular}{@{}lcccc|c@{}}
\toprule
Layer & $\rho(16)$ & $\rho(64)$ & $\rho(256)$ & $\rho(1024)$ &
best speedup\\
\midrule
6  & 0.185 & 0.347 & 0.605 & 0.894 & $1.97\times$\\
12 & 0.125 & 0.278 & 0.547 & 0.872 & $1.85\times$\\
18 & 0.125 & 0.271 & 0.532 & 0.863 & $1.82\times$\\
24 & 0.126 & 0.268 & 0.512 & 0.843 & $1.75\times$\\
30 & 0.168 & 0.330 & 0.582 & 0.870 & $1.88\times$\\
\bottomrule
\end{tabular}
\captionof{table}{Deviation spectra (row space; Qwen3.5-4B, 128 exact per-prompt
Jacobians from an 800-prompt fit) and the resulting deflated-sketch
ceiling, deflation probes charged to the budget.}
\label{tab:rho-supp}
\end{minipage}
\end{center}

\begin{center}
\begin{minipage}{0.96\textwidth}
\centering
\small
\setlength{\tabcolsep}{3.8pt}
\begin{tabular}{@{}lrrr@{}}
\toprule
Stage (all $5{,}120$ seeds, 27B) & s & TFLOP/s & \%peak\\
\midrule
MLP pullback & 35.3 & 542 & 97.5\\
\gdn{} shell, analytic & 17.4 & 357 & 64.2\\
recurrent core (cached apply) & 15.7 & 14 & ---\\
attention blocks & 10.2 & 193 & 34.7\\
capture $+$ cache build (once) & 3.4 & --- & ---\\
row accumulation $+$ misc. & 1.6 & --- & ---\\
\midrule
total (median run) & 83.6 & 329 & 59.2\\
\bottomrule
\end{tabular}
\captionof{table}{Stage anatomy of \sys{} at 27B (CUDA-event totals).}
\label{tab:anatomy-supp}
\end{minipage}
\end{center}

\clearpage
\noindent
\begin{minipage}[t]{0.47\textwidth}
\centering
\includegraphics[width=\linewidth]{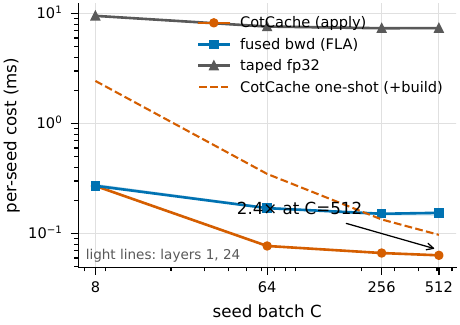}
\captionof{figure}{Per-cotangent cost vs.\ batch size (27B, layer 62; light lines:
layers 1 and 24). The cache pays a one-time build (dashed: build charged
to a single query) and then applies a precomputed operator; asymptotic
ratio vs.\ the fused kernel is $2.4\times$.}
\label{fig:amort-supp}
\end{minipage}
\hfill
\begin{minipage}[t]{0.47\textwidth}
\centering
\includegraphics[width=\linewidth]{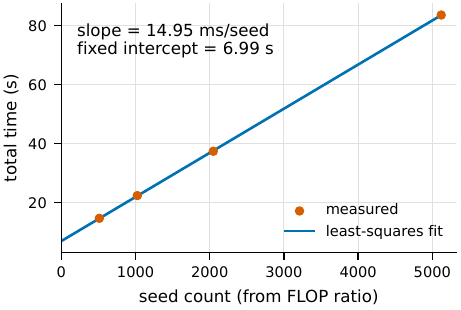}
\captionof{figure}{Sweep time vs.\ cotangent count at 27B: linear with slope
$14.9$~ms/cotangent, intercept $7.0$~s.}
\label{fig:seeds-supp}
\end{minipage}

\begin{center}
\begin{minipage}[t]{0.53\textwidth}
\centering
\includegraphics[width=\linewidth]{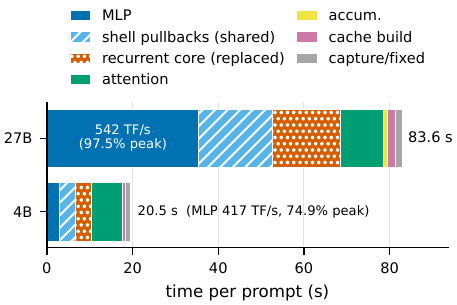}
\captionof{figure}{Stage decomposition at 27B and 4B; hatched stages are shell
pullbacks any exact method must execute.}
\label{fig:anatomy-supp}
\end{minipage}
\end{center}

\begin{center}
\begin{minipage}[t]{0.93\textwidth}
\centering
\includegraphics[width=\linewidth]{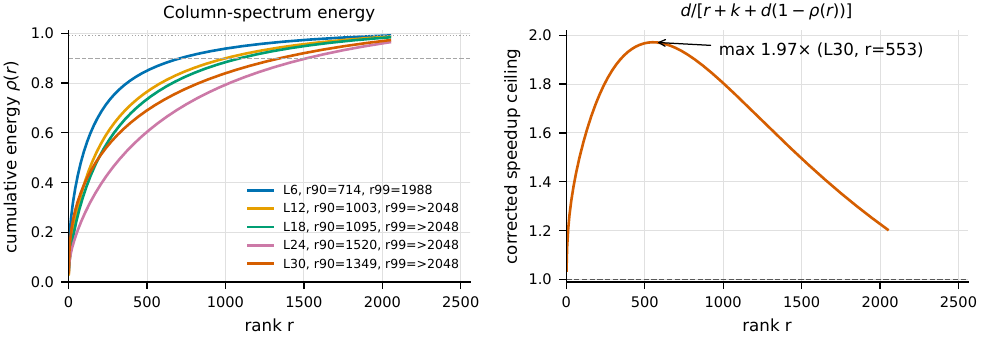}
\captionof{figure}{Deviation-energy curves $\rho(r)$ (column space) and the
resulting deflated-sketch ceiling; best point $1.97\times$.}
\label{fig:nfl-supp}
\end{minipage}
\end{center}

\end{document}